\documentclass[conference]{IEEEtran}
\IEEEoverridecommandlockouts
\usepackage{cite}
\usepackage{amsmath,amssymb,amsfonts}
\usepackage{algorithmic}
\usepackage{graphicx}
\usepackage{textcomp}
\usepackage{siunitx}
\usepackage{mathtools}
\usepackage[table,xcdraw]{xcolor}
\usepackage{hyperref}

\usepackage{multirow}
\usepackage{booktabs}
\usepackage{subcaption}
\usepackage{url}

\usepackage{fancyvrb}
\usepackage{upquote}
\usepackage{float}
\newfloat{listing}{tbp}{lol}
\floatname{listing}{Listing}
\usepackage{tabularx}
\usepackage{threeparttable}  % for table footnotes
\makeatother
\begin{document}

\title{MuFASA - A Domain-Independent Framework for Rapid Prototyping of Multimodal Sensor Fusion Systems\\
\thanks{}}

\author{Michael Hubner$^{1}$, Kilian Wohlleben$^{1}$, Jan Nausner$^{1}$, and Julia Pöschl$^{1}$
\thanks{$^{1}$Center for Digital Safety \& Security, Austrian Institute of Technology GmbH (AIT), Giefinggasse 4, 1210 Vienna, Austria {\tt\small \{firstname\}.\{lastname\}@ait.ac.at}}%
\thanks{The research for this work has received funding from the European Union (EU) under the projects with grant numbers 787021 and 01073985.}
\thanks{The work presented in this article has received funding from the Mobility of the Future programme.}
\thanks{© 2026 IEEE. Accepted for the 18th Symposium Sensor Data Fusion: Trends, Solutions and Applications (SSDF 2026)}
%\thanks{$^{2}$Bernard D. Researcheris with the Department of Electrical Engineering, Wright State University,
%        Dayton, OH 45435, USA
%        {\tt\small b.d.researcher@ieee.org}}%
}

% \author{
% \IEEEauthorblockN{1\textsuperscript{st} Michael Hubner}
% \IEEEauthorblockA{\textit{Center for Digital Safety \& Security} \\
% \textit{Austrian Institute of Technology GmbH}\\
% Vienna, Austria \\
% michael.hubner@ait.ac.at}
% \and

% \IEEEauthorblockN{2\textsuperscript{nd} Jan Nausner}
% \IEEEauthorblockA{\textit{Center for Digital Safety \& Security} \\
% \textit{Austrian Institute of Technology GmbH}\\
% Vienna, Austria \\
% jan.nausner@ait.ac.at}
% \and

% \IEEEauthorblockN{3\textsuperscript{rd} Kilian Wohlleben}
% \IEEEauthorblockA{\textit{Center for Digital Safety \& Security} \\
% \textit{Austrian Institute of Technology GmbH}\\
% Vienna, Austria \\
% kilian.wohlleben@ait.ac.at}
% \and

% \IEEEauthorblockN{4\textsuperscript{th} Julia Pöschl}
% \IEEEauthorblockA{\textit{Center for Digital Safety \& Security} \\
% \textit{Austrian Institute of Technology GmbH}\\
% Vienna, Austria \\
% julia.poeschl@ait.ac.at}
% }
\maketitle

\begin{abstract}
Multimodal sensor fusion is essential for situational awareness, yet building a working fusion system still demands deep expertise in both fusion theory and system integration. Established fusion taxonomies describe what a fusion process should accomplish. They do not specify how to build one. This gap leaves practitioners without a direct path from architectural design to a working, executable system.

This paper introduces MuFASA, a domain-independent framework for rapid prototyping of multimodal fusion systems. MuFASA represents fusion systems as Fusion Graphs: directed acyclic graphs bounded by an explicit Input/Output layer, in which type-compatible wiring alone governs composition. A minimal data model and a declarative Python API let practitioners build a working system in a small number of lines of code, then refine it iteratively as domain understanding grows. The same graph runs unchanged from offline prototyping to live operational deployment.
The paper demonstrates MuFASA across two real-world showcases, land and maritime border security and railway security, both operating under controlled real-world conditions. MuFASA is released as open-source software, and complements existing estimation-focused frameworks such as Stone Soup.
\end{abstract}

\begin{IEEEkeywords}
MuFASA, sensor data fusion, heterogeneous sensor fusion, fusion graph, rapid prototyping, situational awareness, detection-level fusion, software development, open source, 
\end{IEEEkeywords}

\section{Introduction}
\label{sec:introduction}

Modern sensing environments increasingly rely on heterogeneous sensor systems, including cameras, radar, LiDAR, and external contextual data sources. While individual sensing technologies have improved significantly in isolation, operational deployments consistently reveal two compounding challenges. First, sensors that perform adequately under controlled conditions accumulate false positives and missed detections under real-world variability. Secondly, the integration of multiple modalities into a coherent fusion system requires substantial domain- and architecture-specific engineering effort. The result is that fusion system development remains largely inaccessible to practitioners without expertise in both fusion theory and system integration.

Established information fusion models, including the taxonomy by Luo and Kay, the input-output classification by Dasarathy, and the JDL processing hierarchy provide well-founded conceptual frameworks for structuring the fusion process. However, these models are descriptive in nature and do not directly specify how fusion systems can be constructed, configured, or iterated upon in practice. The gap between fusion theory and executable fusion system design remains largely unaddressed by existing tooling.

This paper addresses that gap by introducing \textbf{MuFASA, Multimodal Fusion Architecture for Sensor Applications}, a framework developed at the Austrian Institute of Technology (AIT) for rapid prototyping of multimodal sensor fusion systems. MuFASA makes three targeted contributions:

\begin{itemize}
    \item \textbf{A Graph-based Architectural Representation.} A Fusion Graph structures fusion systems as directed acyclic graphs in which Input and Output nodes form the boundary layer, while interior processing nodes compose the fusion logic through type-compatible wiring alone. \\

    \item \textbf{A Detection-level Interoperability Layer} implemented through IO nodes, which translate heterogeneous external data sources into a representation that makes only minimal assumptions on the data: a spatial information and, where order matters, a timestamp. All outputs and intermediate results conform to this same minimal representation, ensuring that fusion architectures transfer across application domains without modification to the interior fusion logic. \\

    \item \textbf{A Declarative Python API}, inspired by the compositional design of Keras~\cite{chollet_keras_2015}, that enables practitioners to define and execute fusion systems from sensor observations in a small number of lines of code. Custom fusion logic and domain-specific observation classes are integrated through inheritance without modifying the core framework.
\end{itemize}

 MuFASA does not aim to replace expert knowledge in fusion theory. Rather, it lowers the initial barrier to building a working fusion system. It reduces upfront data engineering effort and offers a familiar, declarative programming model. Built-in visualization and debugging support let practitioners inspect their domain's fusion characteristics empirically, before committing to an operational architecture.

\section{Related Work}
\label{sec:related_work}

\subsection{Fusion Taxonomies and Models}
\label{sec:taxonomies}

The information fusion community has developed a set of well-established conceptual frameworks for describing the fusion process. The taxonomy introduced by Luo and Kay~\cite{luo_multisensor_1989} classifies fusion according to the abstraction level at which it occurs: signal-, feature-, and decision-level fusion. Dasarathy~\cite{dasarathy_sensor_1997} extended this with an input-output oriented classification capturing transformations between data and information abstraction levels. The JDL model~\cite{steinberg_revisions_1999} defines a hierarchical processing structure ranging from object refinement through situation and threat assessment to process refinement. Cognitive perspectives, such as Endsley's situational awareness model~\cite{endsley_toward_1995}, complement these by emphasizing the human-centric aspects of information use, while the Omnibus model~\cite{bedworth_omnibus_2000} consolidates multiple fusion perspectives into a unified conceptual structure.

Despite their differences, these models share a common limitation: They are descriptive frameworks that characterize what fusion systems should accomplish, but do not specify how fusion processes can be implemented within a coherent, executable system architecture. MuFASA is directly motivated by this gap. Rather than encoding any one of these taxonomies into a fixed processing structure, it provides a graph architecture whose assembled instances remain interpretable against established models such as these.

\subsection{Existing Frameworks}
\label{sec:existing_frameworks}

Elmenreich~\cite{elmenreich_review_2007} systematically distinguishes between abstract fusion models, generic architectures, and rigid architectures. This classification remains accurate today. The majority of established fusion frameworks fall into the abstract or generic categories, but the gap between fusion theory and executable system design remains largely unaddressed.

Stone Soup~\cite{last_stone_2019} is the most relevant actively maintained framework of the community. It provides an open-source, modular environment for tracking and state estimation in which components can be composed to build and evaluate multi-target tracking and fusion algorithms. Both Stone Soup and the MATLAB Sensor Fusion and Tracking Toolbox~\cite{the_mathworks_inc_sensor_2024} operate at the detection level and provide rich libraries of estimation and tracking algorithms. Their orientation is algorithm-centric. Their main contribution is to provide fusion methods rather than the composition of fusion architectures. MuFASA is complementary in this regard. It focuses on composing complete fusion systems from heterogeneous data sources, not on providing estimation algorithms. Stone Soup and MuFASA have strong synergies, which are discussed in Section~\ref{sec:synergies}.

A graph-based pipeline concept most structurally similar to MuFASA was realized in the Common Data Fusion Framework (CDFF)~\cite{dominguez_common_2020}, which organizes fusion processing as a data flow graph of atomic processing nodes, with sensor data flowing in and fusion products flowing out. However, the CDFF is tightly coupled to space robotics middleware, implemented in C++, and has not seen active development or community adoption beyond its original project consortium.

To the best of the authors' knowledge, no domain-independent framework exists that provides a composable graph architecture for structuring multimodal sensor fusion systems, leaving practitioners without a direct, low-effort path from architectural design to a working, executable system.

% ============================================================
\section{Design Principles}
% ============================================================

\subsection{Detection Level Agnosticism}
\label{sec:interoperability}
MuFASA operates at the detection level rather than on raw sensor signals, positioning the framework downstream of perception and upstream of decision support. Only minimal assumptions are made about the data. For a discrete detection, this means a spatial location and, where order matters, a timestamp. For spatially distributed data (i.e.: map data), the same assumptions apply. This scoping decouples the fusion architecture from any specific sensor modality, so adapting to a new domain requires only changes at the Input/Output boundary, never to an interior processing node. The concrete data representations are introduced in Section~\ref{sec:data-model}

% ------------------------------------------------------------
\subsection{Explicit and Transparent Fusion Architecture}
\label{sec:composition}
% ------------------------------------------------------------
MuFASA interprets fusion systems as directed acyclic graphs bounded by an explicit Input/Output node layer, making the architecture explicit and directly executable. Connecting nodes is governed by type compatibility alone, with no fixed processing order imposed. This compatibility is strictly enforced. A wiring is only valid if the declared types match. Each processing stage remains introspectable without modifying the surrounding architecture, supporting iterative development and systematic evaluation. The formal graph structure and node categories are defined in Section~\ref{sec:bfg}.

% ------------------------------------------------------------
\subsection{Rapid Prototyping}
\label{sec:rapid_prototyping}
% ------------------------------------------------------------
MuFASA lowers the initial barrier to building a working fusion system. The minimal data model removes upfront data-engineering effort, and a declarative Python API enables practitioners to define and execute complete multi-node graphs in a small number of lines of code. Initial systems are constructed quickly, empirically evaluated, and extended as domain understanding develops. The same graph executes unchanged against recorded or live data, so refinement carries directly into operational use. The API and its extension mechanisms are illustrated in Section~\ref{sec:python-api}, whereas operational deployment is discussed in Section~\ref{sec:applications}

% ============================================================
% MuFASA -- Section IV: The Concept
% Consolidated revised draft
% ============================================================
\section{The Concept}

MuFASA structures fusion system design around the Fusion Graph. This section defines the Fusion Graph itself (Section~\ref{sec:bfg}), the minimal data representation it operates on (Section~\ref{sec:data-model}), and the declarative Python API used to construct it (Section~\ref{sec:python-api}).

\subsection{The Fusion Graph}
\label{sec:bfg}

\begin{figure}
    \centering
    \includegraphics[width=0.6\linewidth]{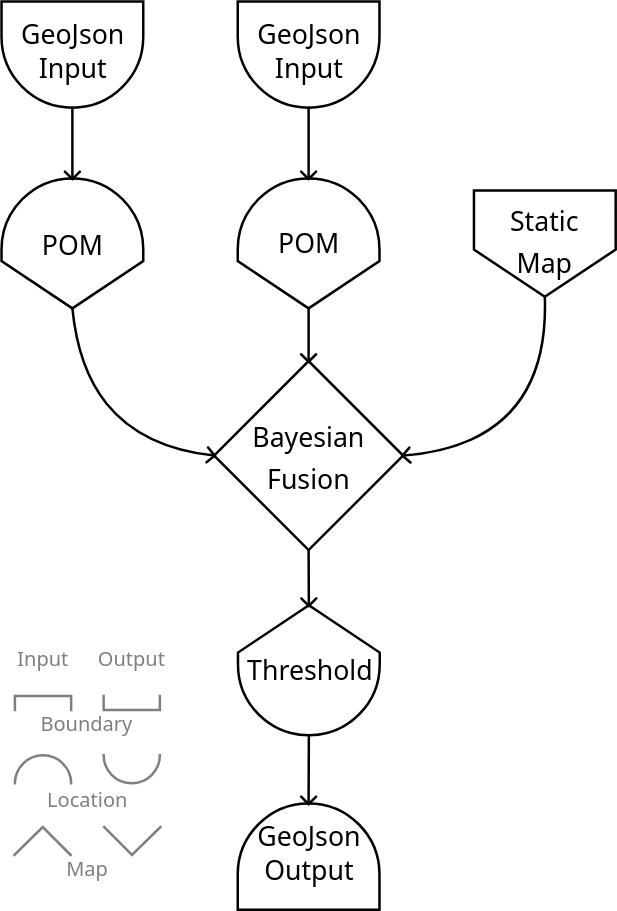}
    \caption{A Fusion Graph visualization of the exemplary fusion pipeline from Section \ref{sec:python-api}. Data flows from top to bottom. Node shapes represent accepted (top half) and produced (bottom half) data types: squared for boundary (no data since input or output node), rounded for locations and pointed for maps.}
    \label{fig:fusion_graph}
\end{figure}

MuFASA represents fusion systems as Fusion Graphs, building on the idea from \cite{10773745}. A Fusion Graph is a directed acyclic graph whose nodes correspond to processing stages and whose edges encode information flow, bounded by an explicit Input/Output node layer. Input nodes have no incoming edges, Output nodes have no outgoing edges. This boundary is the sole interface with external data. Internal processing nodes operate exclusively on the minimal data representation defined in Section \ref{sec:data-model}. They declare their accepted input types and output type explicitly, and connect wherever these types are compatible, independent of category or processing order. An examplary Fusion Graph is visualized in Figure \ref{fig:fusion_graph}.

The current implementation groups Processing nodes by function. Examples are accumulating evidence into spatial fields, combining fields, extracting discrete detections from fields, tracking objects over time, and general-purpose filtering. This grouping provides structural convenience, not an architectural constraint, and may be restructured as the framework matures. Because every node shares this minimal type contract, any processing stage can be tapped without modifying the graph. A visualization node, attached to a processing node's output alongside the graph's regular Output nodes, gives practitioners a way to debug intermediate results directly. This shared contract also defines a minimal case. A single Input node connected to a single Output node is already a valid, executable graph, performing no fusion at all. Complexity is introduced incrementally with no architectural constraint on graph size. All Processing node types are open to extension through class inheritance, so practitioners integrate domain-specific processing without modifying the core framework (cf. Design Principle~\ref{sec:rapid_prototyping}). Processing is event-driven. This means that each node updates its state directly upon receiving an observation, with no separate clock driving the system. This is what allows the same graph, unchanged, to run against recorded data during prototyping and against a live stream operationally. Practical implications are discussed in Section~\ref{sec:operational-integration}).

\subsection{Data Models}
\label{sec:data-model}

All data within a Fusion Graph is represented as one of two root data classes: \texttt{Location} or \texttt{Map}. This keeps the entry point into MuFASA deliberately minimal.
A \texttt{Location} represents a spatially discrete detection comprising a geometry, a timestamp, and a free-form \texttt{properties} dictionary for metadata. A \texttt{Map} represents a spatially distributed detection comprising a raster array paired with an affine transform and coordinate reference system (CRS), together georeferencing each cell to real-world coordinates, and a timestamp.

\begin{figure}
    \centering
    \includegraphics[width=1.0\linewidth]{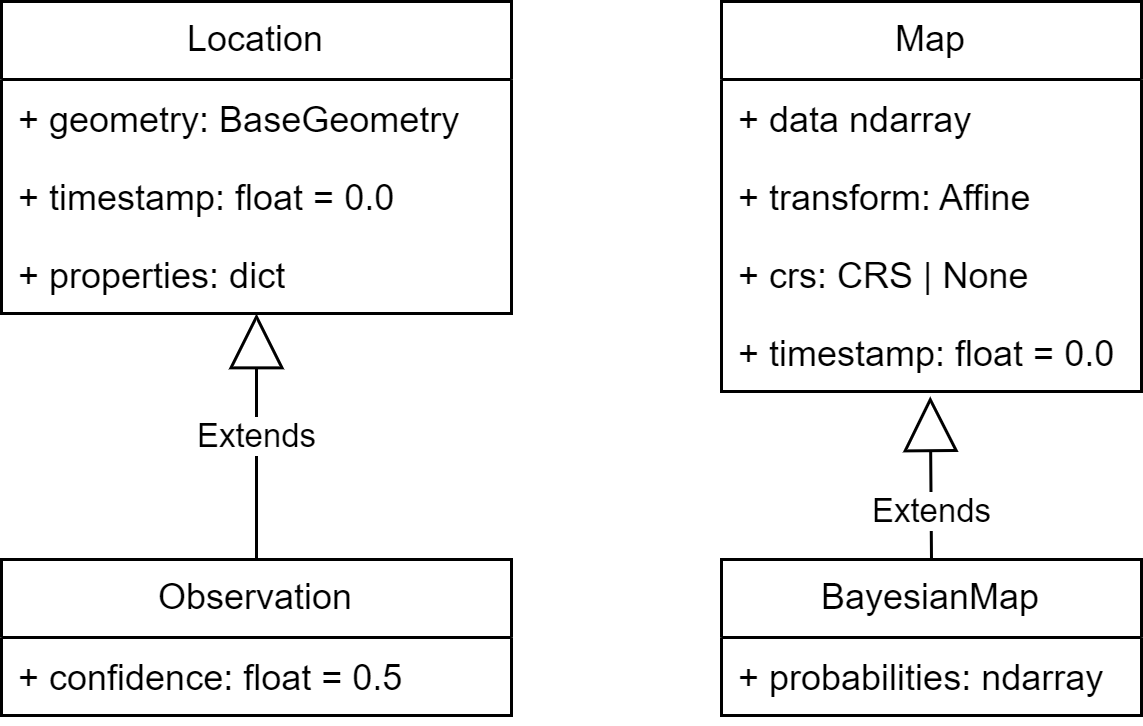}
    \caption{Class diagram of root data models and extension mechanism showcased by their probabilistic subclasses}
    \label{fig:class_diagram}
\end{figure}

MuFASA supports transformation between WGS84 and any coordinate reference system defined by an EPSG code, applied at the IO boundary. Internally, only one representation exists. MuFASA assumes this internal frame is Cartesian, though individual nodes, such as tracking, may operate in any frame. The framework assumes the practitioner knows the coordinate frame their own data is given in. This is the complete entry requirement, regardless of source format. A GeoJSON feature carrying only a geometry, for example, is a valid \texttt{Location} source. A GeoTIFF encoding a probability field, already carrying its own transform and CRS, is a valid \texttt{Map} source. From the practitioner's perspective, connecting any of these requires only selecting the corresponding Input node. The translation is handled transparently. 

The built-in \texttt{Observation} class illustrates the extension mechanism at its simplest. It subclasses \texttt{Location}, adding only a confidence estimate. \texttt{BayesianMap}, storing values in log-odds space, applies the same mechanism to \texttt{Map}. Both are examples, not the limit of what subclassing supports. The class diagrams are shown in Figure \ref{fig:class_diagram}.

\texttt{Location}'s \texttt{properties} dictionary is intended for metadata. Any node can also write its own metadata into this dictionary, whether or not another node ever reads it. When a model's own logic requires specific attributes, defining a subclass with those attributes as class members is the intended approach, keeping them explicit in the type system rather than buried in an untyped dictionary. Each node declares its expected input and output types explicitly. A node expecting \texttt{Location} accepts any subclass without modification, so compatibility is enforced by the class hierarchy, not by convention.

\subsection{The Declarative Python API}
\label{sec:python-api}

The following example illustrates a complete, executable fusion system for a two-sensor scenario with a static contextual prior, Bayesian fusion, and a threshold-based extraction step. Nodes are callable objects, inspired by the compositional design of Keras~\cite{chollet_keras_2015}. The fusion graph is expressed through functional composition. This makes the system structure directly readable from the code:

%\begin{lstlisting}[
%    language=Python,
%    basicstyle=\ttfamily\footnotesize,
%    numbers=left,
%    numbersep=5pt,
%    numberblanklines=false,
%    captionpos=b,
%    caption={
%        A Fusion Graph defined in Python code
%        \label{example-fusion-graph-code}
%    }
%]
\begin{listing}[!ht]
% Pre-highlighted with Pygments (style: lovelace); replaces the minted block.
\begingroup
\makeatletter

\makeatletter
\def\PY@reset{\let\PY@it=\relax \let\PY@bf=\relax%
    \let\PY@ul=\relax \let\PY@tc=\relax%
    \let\PY@bc=\relax \let\PY@ff=\relax}
\def\PY@tok#1{\csname PY@tok@#1\endcsname}
\def\PY@toks#1+{\ifx\relax#1\empty\else%
    \PY@tok{#1}\expandafter\PY@toks\fi}
\def\PY@do#1{\PY@bc{\PY@tc{\PY@ul{%
    \PY@it{\PY@bf{\PY@ff{#1}}}}}}}
\def\PY#1#2{\PY@reset\PY@toks#1+\relax+\PY@do{#2}}

\@namedef{PY@tok@w}{\def\PY@tc##1{\textcolor[rgb]{0.66,0.56,0.16}{##1}}}
\@namedef{PY@tok@c}{\let\PY@it=\textit\def\PY@tc##1{\textcolor[rgb]{0.53,0.53,0.53}{##1}}}
\@namedef{PY@tok@ch}{\let\PY@it=\textit\def\PY@tc##1{\textcolor[rgb]{0.16,0.44,0.53}{##1}}}
\@namedef{PY@tok@cm}{\let\PY@it=\textit\def\PY@tc##1{\textcolor[rgb]{0.53,0.53,0.53}{##1}}}
\@namedef{PY@tok@cp}{\def\PY@tc##1{\textcolor[rgb]{0.16,0.60,0.44}{##1}}}
\@namedef{PY@tok@k}{\def\PY@tc##1{\textcolor[rgb]{0.16,0.22,0.69}{##1}}}
\@namedef{PY@tok@kc}{\let\PY@it=\textit\def\PY@tc##1{\textcolor[rgb]{0.27,0.27,0.27}{##1}}}
\@namedef{PY@tok@kd}{\let\PY@it=\textit\def\PY@tc##1{\textcolor[rgb]{0.16,0.22,0.69}{##1}}}
\@namedef{PY@tok@kt}{\let\PY@it=\textit\def\PY@tc##1{\textcolor[rgb]{0.16,0.22,0.69}{##1}}}
\@namedef{PY@tok@o}{\def\PY@tc##1{\textcolor[rgb]{0.40,0.40,0.40}{##1}}}
\@namedef{PY@tok@ow}{\def\PY@tc##1{\textcolor[rgb]{0.66,0.28,0.66}{##1}}}
\@namedef{PY@tok@p}{\def\PY@tc##1{\textcolor[rgb]{0.53,0.53,0.53}{##1}}}
\@namedef{PY@tok@na}{\def\PY@tc##1{\textcolor[rgb]{0.22,0.50,0.22}{##1}}}
\@namedef{PY@tok@nb}{\def\PY@tc##1{\textcolor[rgb]{0.22,0.50,0.22}{##1}}}
\@namedef{PY@tok@bp}{\let\PY@it=\textit\def\PY@tc##1{\textcolor[rgb]{0.22,0.50,0.22}{##1}}}
\@namedef{PY@tok@nc}{\def\PY@tc##1{\textcolor[rgb]{0.16,0.44,0.53}{##1}}}
\@namedef{PY@tok@no}{\def\PY@tc##1{\textcolor[rgb]{0.72,0.35,0.13}{##1}}}
\@namedef{PY@tok@nd}{\def\PY@tc##1{\textcolor[rgb]{0.16,0.44,0.53}{##1}}}
\@namedef{PY@tok@ni}{\def\PY@tc##1{\textcolor[rgb]{0.44,0.56,0.19}{##1}}}
\@namedef{PY@tok@ne}{\def\PY@tc##1{\textcolor[rgb]{0.56,0.53,0.16}{##1}}}
\@namedef{PY@tok@nf}{\def\PY@tc##1{\textcolor[rgb]{0.47,0.35,0.25}{##1}}}
\@namedef{PY@tok@fm}{\def\PY@tc##1{\textcolor[rgb]{0.72,0.35,0.13}{##1}}}
\@namedef{PY@tok@nl}{\def\PY@tc##1{\textcolor[rgb]{0.16,0.60,0.44}{##1}}}
\@namedef{PY@tok@nn}{\def\PY@tc##1{\textcolor[rgb]{0.16,0.60,0.44}{##1}}}
\@namedef{PY@tok@nt}{\def\PY@tc##1{\textcolor[rgb]{0.16,0.22,0.69}{##1}}}
\@namedef{PY@tok@nv}{\def\PY@tc##1{\textcolor[rgb]{0.69,0.25,0.25}{##1}}}
\@namedef{PY@tok@vg}{\def\PY@tc##1{\textcolor[rgb]{0.56,0.53,0.16}{##1}}}
\@namedef{PY@tok@vm}{\def\PY@tc##1{\textcolor[rgb]{0.72,0.35,0.13}{##1}}}
\@namedef{PY@tok@s}{\def\PY@tc##1{\textcolor[rgb]{0.72,0.22,0.22}{##1}}}
\@namedef{PY@tok@sa}{\def\PY@tc##1{\textcolor[rgb]{0.27,0.27,0.27}{##1}}}
\@namedef{PY@tok@sc}{\def\PY@tc##1{\textcolor[rgb]{0.66,0.28,0.66}{##1}}}
\@namedef{PY@tok@dl}{\def\PY@tc##1{\textcolor[rgb]{0.72,0.35,0.13}{##1}}}
\@namedef{PY@tok@sd}{\let\PY@it=\textit\def\PY@tc##1{\textcolor[rgb]{0.72,0.35,0.13}{##1}}}
\@namedef{PY@tok@se}{\def\PY@tc##1{\textcolor[rgb]{0.44,0.56,0.19}{##1}}}
\@namedef{PY@tok@si}{\let\PY@ul=\underline\def\PY@tc##1{\textcolor[rgb]{0.72,0.22,0.22}{##1}}}
\@namedef{PY@tok@sx}{\def\PY@tc##1{\textcolor[rgb]{0.66,0.28,0.66}{##1}}}
\@namedef{PY@tok@sr}{\def\PY@tc##1{\textcolor[rgb]{0.66,0.28,0.66}{##1}}}
\@namedef{PY@tok@m}{\def\PY@tc##1{\textcolor[rgb]{0.27,0.27,0.27}{##1}}}
\@namedef{PY@tok@gd}{\def\PY@tc##1{\textcolor[rgb]{0.75,0.16,0.16}{##1}}}
\@namedef{PY@tok@ge}{\let\PY@it=\textit}
\@namedef{PY@tok@gr}{\def\PY@tc##1{\textcolor[rgb]{0.75,0.16,0.16}{##1}}}
\@namedef{PY@tok@gh}{\def\PY@tc##1{\textcolor[rgb]{0.40,0.40,0.40}{##1}}}
\@namedef{PY@tok@gu}{\def\PY@tc##1{\textcolor[rgb]{0.27,0.27,0.27}{##1}}}
\@namedef{PY@tok@gi}{\def\PY@tc##1{\textcolor[rgb]{0.22,0.50,0.22}{##1}}}
\@namedef{PY@tok@go}{\def\PY@tc##1{\textcolor[rgb]{0.40,0.40,0.40}{##1}}}
\@namedef{PY@tok@gp}{\def\PY@tc##1{\textcolor[rgb]{0.27,0.27,0.27}{##1}}}
\@namedef{PY@tok@gs}{\let\PY@bf=\textbf}
\@namedef{PY@tok@ges}{\let\PY@bf=\textbf\let\PY@it=\textit}
\@namedef{PY@tok@gt}{\def\PY@tc##1{\textcolor[rgb]{0.16,0.22,0.69}{##1}}}
\@namedef{PY@tok@err}{\def\PY@bc##1{{\setlength{\fboxsep}{0pt}\colorbox[rgb]{0.66,0.28,0.66}{\strut ##1}}}}
\@namedef{PY@tok@kn}{\def\PY@tc##1{\textcolor[rgb]{0.16,0.22,0.69}{##1}}}
\@namedef{PY@tok@kp}{\def\PY@tc##1{\textcolor[rgb]{0.16,0.22,0.69}{##1}}}
\@namedef{PY@tok@kr}{\def\PY@tc##1{\textcolor[rgb]{0.16,0.22,0.69}{##1}}}
\@namedef{PY@tok@vc}{\def\PY@tc##1{\textcolor[rgb]{0.69,0.25,0.25}{##1}}}
\@namedef{PY@tok@vi}{\def\PY@tc##1{\textcolor[rgb]{0.69,0.25,0.25}{##1}}}
\@namedef{PY@tok@sb}{\def\PY@tc##1{\textcolor[rgb]{0.72,0.22,0.22}{##1}}}
\@namedef{PY@tok@s2}{\def\PY@tc##1{\textcolor[rgb]{0.72,0.22,0.22}{##1}}}
\@namedef{PY@tok@sh}{\def\PY@tc##1{\textcolor[rgb]{0.72,0.22,0.22}{##1}}}
\@namedef{PY@tok@s1}{\def\PY@tc##1{\textcolor[rgb]{0.72,0.22,0.22}{##1}}}
\@namedef{PY@tok@ss}{\def\PY@tc##1{\textcolor[rgb]{0.72,0.22,0.22}{##1}}}
\@namedef{PY@tok@mb}{\def\PY@tc##1{\textcolor[rgb]{0.27,0.27,0.27}{##1}}}
\@namedef{PY@tok@mf}{\def\PY@tc##1{\textcolor[rgb]{0.27,0.27,0.27}{##1}}}
\@namedef{PY@tok@mh}{\def\PY@tc##1{\textcolor[rgb]{0.27,0.27,0.27}{##1}}}
\@namedef{PY@tok@mi}{\def\PY@tc##1{\textcolor[rgb]{0.27,0.27,0.27}{##1}}}
\@namedef{PY@tok@il}{\def\PY@tc##1{\textcolor[rgb]{0.27,0.27,0.27}{##1}}}
\@namedef{PY@tok@mo}{\def\PY@tc##1{\textcolor[rgb]{0.27,0.27,0.27}{##1}}}
\@namedef{PY@tok@pm}{\def\PY@tc##1{\textcolor[rgb]{0.53,0.53,0.53}{##1}}}
\@namedef{PY@tok@cpf}{\let\PY@it=\textit\def\PY@tc##1{\textcolor[rgb]{0.53,0.53,0.53}{##1}}}
\@namedef{PY@tok@c1}{\let\PY@it=\textit\def\PY@tc##1{\textcolor[rgb]{0.53,0.53,0.53}{##1}}}
\@namedef{PY@tok@cs}{\let\PY@it=\textit\def\PY@tc##1{\textcolor[rgb]{0.53,0.53,0.53}{##1}}}

\def\PYZbs{\char`\\}
\def\PYZus{\char`\_}
\def\PYZob{\char`\{}
\def\PYZcb{\char`\}}
\def\PYZca{\char`\^}
\def\PYZam{\char`\&}
\def\PYZlt{\char`\<}
\def\PYZgt{\char`\>}
\def\PYZsh{\char`\#}
\def\PYZpc{\char`\%}
\def\PYZdl{\char`\$}
\def\PYZhy{\char`\-}
\def\PYZsq{\char`\'}
\def\PYZdq{\char`\"}
\def\PYZti{\char`\~}
% for compatibility with earlier versions
\def\PYZat{@}
\def\PYZlb{[}
\def\PYZrb{]}
\makeatother

\makeatother
\begin{Verbatim}[commandchars=\\\{\},fontsize=\small,baselinestretch=1.2]
\PY{n}{in\PYZus{}a} \PY{o}{=} \PY{n}{GeoJsonInput}\PY{p}{(}\PY{n+nb+bp}{source}\PY{o}{=}\PY{l+s+s2}{\PYZdq{}}\PY{l+s+s2}{sensor\PYZus{}a.geojson}\PY{l+s+s2}{\PYZdq{}}\PY{p}{)}
\PY{n}{in\PYZus{}b} \PY{o}{=} \PY{n}{GeoJsonInput}\PY{p}{(}\PY{n+nb+bp}{source}\PY{o}{=}\PY{l+s+s2}{\PYZdq{}}\PY{l+s+s2}{sensor\PYZus{}b.geojson}\PY{l+s+s2}{\PYZdq{}}\PY{p}{)}
\PY{n}{map\PYZus{}a} \PY{o}{=} \PY{n}{POM}\PY{p}{(}\PY{n+nb+bp}{decay\PYZus{}s}\PY{o}{=}\PY{l+m+mi}{5}\PY{p}{)}\PY{p}{(}\PY{n}{in\PYZus{}a}\PY{p}{)}
\PY{n}{map\PYZus{}b} \PY{o}{=} \PY{n}{POM}\PY{p}{(}\PY{n+nb+bp}{decay\PYZus{}s}\PY{o}{=}\PY{l+m+mi}{1}\PY{p}{)}\PY{p}{(}\PY{n}{in\PYZus{}b}\PY{p}{)}
\PY{n}{static} \PY{o}{=} \PY{n}{StaticMap}\PY{p}{(}\PY{n+nb+bp}{source}\PY{o}{=}\PY{l+s+s2}{\PYZdq{}}\PY{l+s+s2}{priors.geojson}\PY{l+s+s2}{\PYZdq{}}\PY{p}{)}
\PY{n}{fused} \PY{o}{=} \PY{n}{BayesianFusion}\PY{p}{(}\PY{p}{)}\PY{p}{(}\PY{n}{map\PYZus{}a}\PY{p}{,} \PY{n}{map\PYZus{}b}\PY{p}{,} \PY{n}{static}\PY{p}{)}
\PY{n}{detection} \PY{o}{=} \PY{n}{Threshold}\PY{p}{(}\PY{n+nb+bp}{threshold}\PY{o}{=}\PY{l+m+mf}{0.7}\PY{p}{)}\PY{p}{(}\PY{n}{fused}\PY{p}{)}
\PY{n}{out} \PY{o}{=} \PY{n}{GeoJsonOutput}\PY{p}{(}\PY{p}{)}\PY{p}{(}\PY{n}{detection}\PY{p}{)}

\PY{n}{graph} \PY{o}{=} \PY{n}{Graph}\PY{p}{(}\PY{n+nb+bp}{inputs}\PY{o}{=}\PY{p}{[}\PY{n}{in\PYZus{}a}\PY{p}{,} \PY{n}{in\PYZus{}b}\PY{p}{]}\PY{p}{,} 
              \PY{n+nb+bp}{outputs}\PY{o}{=}\PY{p}{[}\PY{n}{out}\PY{p}{]}\PY{p}{)}
\PY{n}{graph}\PY{o}{.}\PY{n}{run}\PY{p}{(}\PY{p}{)}
\end{Verbatim}
\endgroup

\caption{A Fusion Graph defined in Python code}
\label{example-fusion-graph-code}
\end{listing}
%\end{lstlisting}

%\begin{lstlisting}[language=Python, style=pystyle2, caption={A Fusion Graph defined in Python code \label{example-fusion-graph-code}}]
%in_a = GeoJsonInput(source="sensor_a.geojson")
%in_b = GeoJsonInput(source="sensor_b.geojson")
%map_a = POM(decay_s=5)(in_a)
%map_b = POM(decay_s=1)(in_b)
%static = StaticMap(source="priors.geojson")
%fused = BayesianFusion()(map_a, map_b, static)
%detection = Threshold(threshold=0.7)(fused)
%out = GeoJsonOutput()(detection)
%graph = Graph(inputs=[in_a, in_b], outputs=[out])
%graph.run()
%\end{lstlisting}

Ten lines of code define a complete fusion pipeline. \texttt{GeoJsonInput} instances serve as Input nodes. They translate GeoJSON streams into the \texttt{Location} representation introduced in Section~\ref{sec:data-model}. \texttt{GeoJsonOutput} serves as the Output node. It serializes the final result back to GeoJSON. Between these, two nodes accumulate each stream into a spatial field, each at its own temporal decay rate. A static prior is introduced. A Bayesian fusion node combines all three fields. A threshold node then extracts discrete detections from the result. The complete graph runs through a single \texttt{graph.run()} call.

Node parameters, such as the decay rates or the threshold, are explicit in the graph definition. They can be changed directly, without touching any underlying implementation.

% ============================================================
% MuFASA -- Section V: Synergies
% Second draft
% ============================================================

\section{Synergies}
\label{sec:synergies}

MuFASA is a self-contained framework for rapid prototyping and architectural design of multimodal fusion systems. A practitioner can design, execute, and iteratively refine a complete fusion system using MuFASA alone. At the same time, MuFASA's architecture is deliberately open at its boundaries. Deriving custom nodes allows for integration of external libraries. The IO node layer also serves as the natural integration seam to external systems. 

\subsection{Operational Integration}
\label{sec:operational-integration}

Section~\ref{sec:bfg} established that the same graph runs unchanged against recorded data during prototyping and against a live stream operationally. Although, there is a major difference between an offline setting and an operational setting, MuFASA's design decision (online processing and IO layer) lowers the barrier in the transition drastically. MuFASA's built-in IO nodes already include streaming inputs. These ingest incoming data into the fusion graph as it arrives, independent of source.

Integration with a messaging broker, such as ROS2~\cite{macenski_robot_2022} or Apache Kafka~\cite{kreps_kafka_2011}, follows a simple pattern. The fusion graph usually interacts with the messaging broker by consuming data via callbacks that are triggered on the arrival of new data. In a ROS2 publisher-subscriber setup, for example, the graph runs inside a ROS2 node. Each time the subscriber callback receives a message, it is translated into MuFASA's minimal representation and passed directly to a streaming Input node. The fusion graph itself is never touched. Only this translation step is broker-specific. The engineering effort is therefore minimal. This is a direct consequence of the rapid prototyping principle. Node parameters are transparent and explicit. In the ROS2 example, they can be exposed directly as ROS2 node parameters, without introducing a separate configuration mechanism. Tutorials covering integration with different messaging brokers are actively being developed. They will be published on the tutorials page of MuFASA's documentation.

\subsection{Synergies with Stone Soup}
\label{sec:stonesoup}

Stone Soup~\cite{last_stone_2019} is the most relevant actively maintained open-source framework within the ISIF community. Its orientation is algorithm-centric. MuFASA's orientation is architecture-centric. The two frameworks occupy complementary positions in the fusion stack. This is not a coincidence. MuFASA and Stone Soup originate from the same community, with different focus areas. Their underlying data representations are closely adjacent as a result. This shared origin is what keeps the integration thin.

This complementary relationship is already implemented, not only planned. MuFASA's tracking category includes a built-in Kalman tracker that uses Stone Soup as its optional estimation backend. This node is a concrete example of the two frameworks working together rather than competing. Other Stone Soup methods can be adopted the same way, through inheritance, without changes to the surrounding graph. This gives practitioners fast access to Stone Soup's established pool of state estimation and tracking methods, directly usable inside an operational fusion graph.

\section{Applications of MuFASA}
\label{sec:applications}

MuFASA has been applied across multiple operational and experimental domains throughout its development. The showcases in this section are structured demonstrations of how MuFASA's design principles hold under operational conditions. One property cuts across all three. MuFASA operates at the detection level and makes no assumption about target motion, platform mobility, or domain context. The focus of this section lies in demonstration of the design principals. For more details and the graphs used in this applications please refer to the official website: \href{https://mufasa-fusion.org}{MuFASA-Docs}\footnote{https://mufasa-fusion.org}

\subsection{Land \& Maritime Border Security}
\label{sec:app-border}

The border security domain tested MuFASA's support for architectural exploration. The experiments were conducted under a controlled real-world environment. Real operational challenges surface here that simulation does not expose. MuFASA held up well under them, since adapting to the environment happens explicitly, through parameters, or graph changes.

The surveillance task requires detecting and tracking moving objects across heterogeneous sensor networks. Scenarios spanned shore, land, and mixed settings, where for example vessels met on water, people came ashore and continued on land. Objects of interest were vessels, vehicles, and people. Sensors ranged from stationary multispectral cameras (SWIR, RGB, thermal) on shore to UAVs for close inspection and validation. Multiple graph compositions were designed, executed, and compared within the same operational scenario. This directly demonstrates Design Principle~\ref{sec:rapid_prototyping}. 

This exploration yielded a finding beyond performance metrics. Different compositions revealed different characteristics of the sensor network. Restructuring the graph exposed which sensors contributed most under which conditions, and where the architecture was sensitive to degradation. This kind of system-level insight is hard to obtain from single-architecture evaluations. It is a direct benefit of rapid prototyping, meaning exploring the solution space, rather than committing to one design early.

% \begin{figure}[t]
%     \centering
%     % TODO: border security figure --- pending decision (citation-only
%     % vs. deliberately generic illustration of "same sensors, different
%     % graph compositions")
%     \caption{Land \& Maritime Border Security.}
%     \label{fig:app-border}
% \end{figure}

Qualitative results and a detailed discussion of the sensor network analysis are reported in~\cite{patino_fusion_2022} with a focus on land scenarios and \cite{wohlleben_enhancing_2025, markchom_multialtitude_2026} for maritime respectively.

\subsection{Railway Security}
\label{sec:app-railway}

The railway security domain demonstrates MuFASA's support for iterative parameter refinement within a fixed architecture. As in the border case, this took place in a controlled real-world environment.

The surveillance task covers trespassing, sabotage, and vandalism along railway corridors, under both day and night conditions. Objects of interest include persons, objects placed on the track, and vandalism such as breaking glass or spray-can use. All sensors, thermal, radar, and acoustic, were stationary, monitoring a fixed area. The experimental focus was systematic variation of model parameters, such as temporal decay rates and detection thresholds, to characterize behavior under these varying conditions.

This illustrates a different mode of MuFASA usage in comparison to the border case. Rather than exploring the architectural solution space, the practitioner ran controlled empirical experiments within one fixed architecture. Parameters were modified, the graph re-executed, and outputs inspected directly, without framework-level changes between runs. Rapid prototyping also sped up the move into an operational setting. Data was recorded and analyzed offline first. The same graph then moved to a live setting by exchanging the File Input node for a Stream Input node, discussed further in Section~\ref{sec:operational-integration}. Integration with the messaging broker, ROS2 in this case, was correspondingly fast. Qualitative results are reported in~\cite{hubner_bayesian2024, hubner_robust_2024}.

Together, the two showcases point to the same conclusion. Rapid prototyping and an explicit, parametrized fusion graph combine to give high flexibility in operational settings.

\subsection{CBRNE Threats}
\label{sec:app-demining}

The detection, localization and classification of chemical, biological, radiological, nuclear, and explosive (CBRNE) threats challenges a different angle of MuFASA's domain independence, focusing on static (non-moving) objects. In contrast to the border and railway cases, in the context of landmine and Improvised Explosive Devices (IED) detection means fusing evidence about stationary objects distributed across a spatial area. Sensor platforms may themselves be mobile or stationary, depending on the operational context.

This situation differs structurally from the other two showcases. MuFASA's detection-level operation places no constraint on target motion. A stationary object producing an observation with a confidence estimate is processed identically to a moving one. The fusion graph structure, the observation classes, and the IO node boundary all stay unchanged. Only the semantics of the application change, and MuFASA is designed to be indifferent to that. This application is currently under investigation in simulation environments.

Initial results are reported in~\cite{nausner_soda-citron_2026, nausner_evidence_2026}.

\subsection{Summary}
\label{sec:app-summary}

Table~\ref{tab:applications} presents the three application domains from a practitioner's perspective. The columns reflect the dimensions most relevant to that assessment: what is detected, where sensors are deployed, and which modalities are involved. The reference column gives direct evidence for the two proven use-cases.

The three domains differ across these columns in object mobility, platform configuration, and sensor modality. This diversity showcases the domain independence. MuFASA's detection-level abstraction makes no assumption about whether a target is moving or static, whether the platform is fixed or mobile, or which modalities are used. The entry requirement is the same in every case: an observation conforming to one of MuFASA's root data classes. Any practitioner whose sensors meet that requirement can apply MuFASA without modifying the framework.

\begin{table}[t]
\centering
\caption{MuFASA Application Domains}
\label{tab:applications}
\begin{tabular}{@{}p{1.5cm}p{1.8cm}p{1.1cm}p{1.5cm}c@{}}
\toprule
\textbf{Domain} & \textbf{Object of \newline Interest} & \textbf{Platform} & \textbf{Sensors} & \textbf{Refs.} \\
\midrule
Border Surveillance &
Vessels, vehicles, persons &
Fixed \& Mobile (UAV) &
SWIR, \newline RGB, \newline Thermal &
\cite{patino_fusion_2022, wohlleben_enhancing_2025, markchom_multialtitude_2026} \\
\addlinespace
Railway \newline Security &
Persons, \newline placed objects, \newline vandalism &
Fixed &
Thermal, Radar, Acoustic &
\cite{hubner_bayesian2024, hubner_robust_2024} \\
\addlinespace
CBRNE Threats &
Static threats (buried) &
Mobile &
Simulation &
\cite{nausner_evidence_2026, nausner_soda-citron_2026} \\
\bottomrule
\end{tabular}
\end{table}

\section{Discussion}
\label{sec:discussion}

\subsection{Limitations}
\label{sec:limitations}

The detection-level entry point is a scoping decision, not a limitation. It sharpens the framework's focus rather than constraining it. The limitations below concern what sits inside that scope.

Sections~\ref{sec:bfg} and~\ref{sec:operational-integration} state that moving from offline to online operation requires only exchanging the Input node. This holds at the implementation level, but an offline setting and a real-world online setting differ fundamentally. Recorded data is clean and ordered by construction, a live deployment is not. MuFASA does not close this gap by architecture alone. It offers a way to work through it. The same low barrier, iterative refinement, and introspection that aid prototyping help practitioners understand what a live deployment actually surfaces. Fast re-integration lets them act on it quickly. Where no existing node fits, the open architecture and compositional API keep the cost of building one low.

The current node catalog is narrow. It centers on probabilistic occupancy grid mapping, Bayesian inference, and a small set of tracking and filtering nodes. These nodes are not considered novel. They provide established, robust data fusion mechanisms. Any limitations of the underlying methods themselves are out of scope for this paper.

The showcases in Section~\ref{sec:applications} demonstrated the offline-to-online transition, multiple usage modes, and domain independence. Iterative exploration, aided by debugging and visualization, supports building domain understanding as it evolves. What is still missing is a way to close the loop with quantitative results. MuFASA does not currently support built-in performance evaluation.

Debugging and visualization tools exist today, as described in Section~\ref{sec:bfg}. They remain limited in the level of detail they expose for debugging and for developing domain understanding.

Execution is currently single-threaded, running on one CPU core per \texttt{graph.run()} call. Multi-core and GPU-based scaling are not supported yet. This may limit MuFASA when more computationally demanding models are integrated.

\subsection{Future Work}
\label{sec:future-work}

MuFASA's node catalog is deliberately minimal, yet it has already withstood the demands of controlled, real-world environment. It is considered as a foundation, not a ceiling. Releasing MuFASA OS early is a deliberate choice. It lets the community shape the framework's growth directly, rather than waiting for a more complete internal version.

Several directions follow from the limitations above. The developers plan to build further guidance and tooling around the offline-to-online transition, so that the gap between validated and live behavior becomes easier to anticipate, not only easier to react to. The node catalog is expected to grow as adoption grows, driven by contributions rather than solely by internal development. On evaluation, MuFASA explores both integration with Stone Soup's evaluation bench, discussed in Section~\ref{sec:stonesoup}, and a native evaluation framework directly built-in as output node. Debugging and visualization are active development areas, extending beyond what Section~\ref{sec:bfg} describes today. Multi-core and GPU support are planned to address current scalability constraints.

Beyond these, the authors hope to see MuFASA applied to domains not yet explored. The framework's domain independence, established in Section~\ref{sec:applications}, is only as convincing as the range of use cases that test it. The community is invited to extend that range.

% ============================================================
% MuFASA -- Getting Started
% ============================================================

\section{Getting Started}

MuFASA is released as open source software under the Apache 2.0 license and is available on \href{https://github.com/mufasa-fusion/mufasa-fusion}{Github}\footnote{https://github.com/mufasa-fusion/mufasa-fusion}. The authors encourage the community to visit and  share their experience through the relevant channel on Github. \\

\section{Conclusion}
\label{sec:conclusion}

This paper introduced MuFASA, a domain-independent framework that translates the composition of multimodal fusion systems into an explicit, executable graph. Rather than encoding any single fusion taxonomy, MuFASA keeps its data model minimal and lets assembled graphs remain interpretable against established models afterward. This choice, together with an explicit Input/Output layer and event-driven execution, is what lets a system move from offline prototyping to live operational deployment without redesign.

Two real-world showcases, land and maritime border security and railway security, demonstrated this under controlled real-world conditions. Both showed that MuFASA's low barrier to entry and support for iterative refinement hold up once a system transitions from an offline setting into a real-world environment.

MuFASA is released as open-source software with this scope in mind. The author's intention is that it will grow with the range of domains and node types the community brings to it.

\section*{ACKNOWLEDGMENT}
The authors used Sonnet-5.0 (Anthropic) for grammar and language editing assistance.

\bibliographystyle{ieeetr}
\bibliography{2026--SSDF-MuFASA-Whitepaper}

\end{document}